\providecommand{\preprintmode}{1}   
\documentclass{article}

\newif\ifpreprint
\ifnum\preprintmode=1 \preprinttrue \fi

\ifpreprint
  \usepackage{iclr2027_preprint,times}   
  \iclrfinalcopy                         
\else
  \usepackage{iclr2027_conference,times}
\fi

\usepackage{amsmath,amsfonts,bm}

\def\eqref#1{equation~\ref{#1}}

\def\1{\bm{1}}

\DeclareMathAlphabet{\mathsfit}{\encodingdefault}{\sfdefault}{m}{sl}
\SetMathAlphabet{\mathsfit}{bold}{\encodingdefault}{\sfdefault}{bx}{n}

\usepackage{hyperref}
\usepackage{url}
\usepackage{alltt}
\usepackage[most]{tcolorbox}
\usepackage{xcolor}
\usepackage{enumitem}
\usepackage{amssymb}
\usepackage{graphicx}

\newtcolorbox{wordlistbox}[1]{
    enhanced,
    breakable,
    colback=black!2,
    colframe=black!25,
    colbacktitle=black!7,
    coltitle=black,
    title={#1},
    fonttitle=\bfseries\ttfamily,
    boxrule=0.5pt,
    arc=2mm,
    left=2mm,
    right=2mm,
    top=1.5mm,
    bottom=1.5mm,
    before skip=8pt,
    after skip=8pt
}

\definecolor{promptblue}{RGB}{245,247,252}
\definecolor{promptgray}{RGB}{100,100,100}

\newtcolorbox{promptbox}{
    enhanced,
    width=\textwidth,
    colback=promptblue,
    colframe=promptgray,
    boxrule=0.8pt,
    arc=0pt,
    outer arc=0pt,
    left=8pt,
    right=8pt,
    top=7pt,
    bottom=7pt,
    drop shadow={black!20!white},
}

\newtcbox{\inlinebox}{
    on line,
    colback=gray!20,
    colframe=gray!20,
    boxrule=0pt,
    arc=0pt,
    left=4pt,
    right=4pt,
    top=1pt,
    bottom=1pt,
    boxsep=0pt
}

\definecolor{myyellow}{RGB}{252, 176, 61}
\definecolor{mygreen}{RGB}{86,188,108}
\newcommand{\coloredcircle}[1]{%
  \textcolor{#1}{\scalebox{1.2}{\(\bullet\)}}%
}

\title{Language models use both proactive \\and retroactive mechanisms to make \\compositional inferences}

\author{Simon Jerome Han\textsuperscript{1}\thanks{Equal contribution.} \quad
Amir Zur\textsuperscript{1}\footnotemark[1] \quad
Thomas Icard\textsuperscript{1,2} \quad
James L. McClelland\textsuperscript{1} \\[0.5em]
\textsuperscript{1}Stanford University \quad
\textsuperscript{2}Goodfire \\[0.5em]
}

\newcommand{\revcolor}{black}
\newcommand{\rev}[1]{\textcolor{\revcolor}{#1}}

\begin{document}

\maketitle
    
\begin{abstract}

One of the most powerful features of modern language models (LMs) is their ability to generalize about novel in-context information. A fundamental component of this ability is \emph{compositional inference}: the capacity to combine multiple new relations such as `Tom's father is Steve' and `Jim's father is Tom' 
in order to arrive at an unstated inference such as `Jim's grandfather is Steve'. 
In this work, we study how LMs make these kinds of inferences. Using a variety of causal interventions on Llama 3.1 405B Instruct, we first demonstrate that 405B Instruct uses two functionally independent mechanisms to do so: a \emph{proactive mechanism} that makes generalizations as soon as information is available in-context, and a \emph{retroactive mechanism} that reasons about what is in-context only when it is necessary for predicting the immediate next token. We then consider \emph{why} 405B Instruct uses two different mechanisms to make compositional inferences. We find that 405B Instruct uses contextual information to choose when to use the proactive mechanism, and that the proactive mechanism enables it to make deeper inferences than what the retroactive mechanism supports on its own. 
Taken together, our work finds that LMs use two distinct and interpretable mechanisms to infer novel relations from in-context information, and that LMs use contextual cues to decide when to precompute relevant information for later inferences.

\end{abstract}
\section{Introduction}
\label{intro}

Much of the success of language models (LMs) can be attributed to their ability to generalize about new information provided in-context \citep{brown2020language, garg2022can}. For example, hundreds of millions of LM users now populate LM context windows every day with personal data and esoteric queries that could not have possibly appeared in the model's training data. Yet, LMs respond flexibly and compellingly to these novel contexts, motivating their meteoric rise as general purpose systems.

What mechanisms enable this flexibility, and what are their underlying primitives? To answer these questions, one popular line of work has studied \emph{entity binding}, the ability of an LM to understand direct relations between objects described in-context \citep{kim2023entity}. In this work, we study another important ability that builds on entity binding: \emph{compositional inference}, the ability to combine multiple new relations described in-context to make a new inference \citep{sinha2019clutrr}.

Compositional inference is a fundamental primitive of generalization and complex reasoning \citep{fodor1988connectionism,lake2016building}. Consider, for example, the following inputs:

\begin{quote}
    
    Tom's father is Steve. Jim's father is Tom.  Who is Jim's grandfather?
    
    The bus is in the warehouse. The pen is in the bus. Which building is the pen in?

    All F love P. All C are a type of F. What do all C love?
    
\end{quote}

Here, entity binding enables LMs to relate pairs of tokens such as `Tom' and `Steve' or `pen' and `bus', but it is compositional inference that allows LMs to combine these bound relations to extract higher level inferences such as `Jim's grandfather is Steve' or `All C love P' in order to respond correctly to the questions.
Although seemingly mundane, these examples represent a most basic computation that pervades both human and LM thought. How, then, do LMs do it?
\begin{figure}[t]
\begin{center}
   \includegraphics[width=\linewidth]{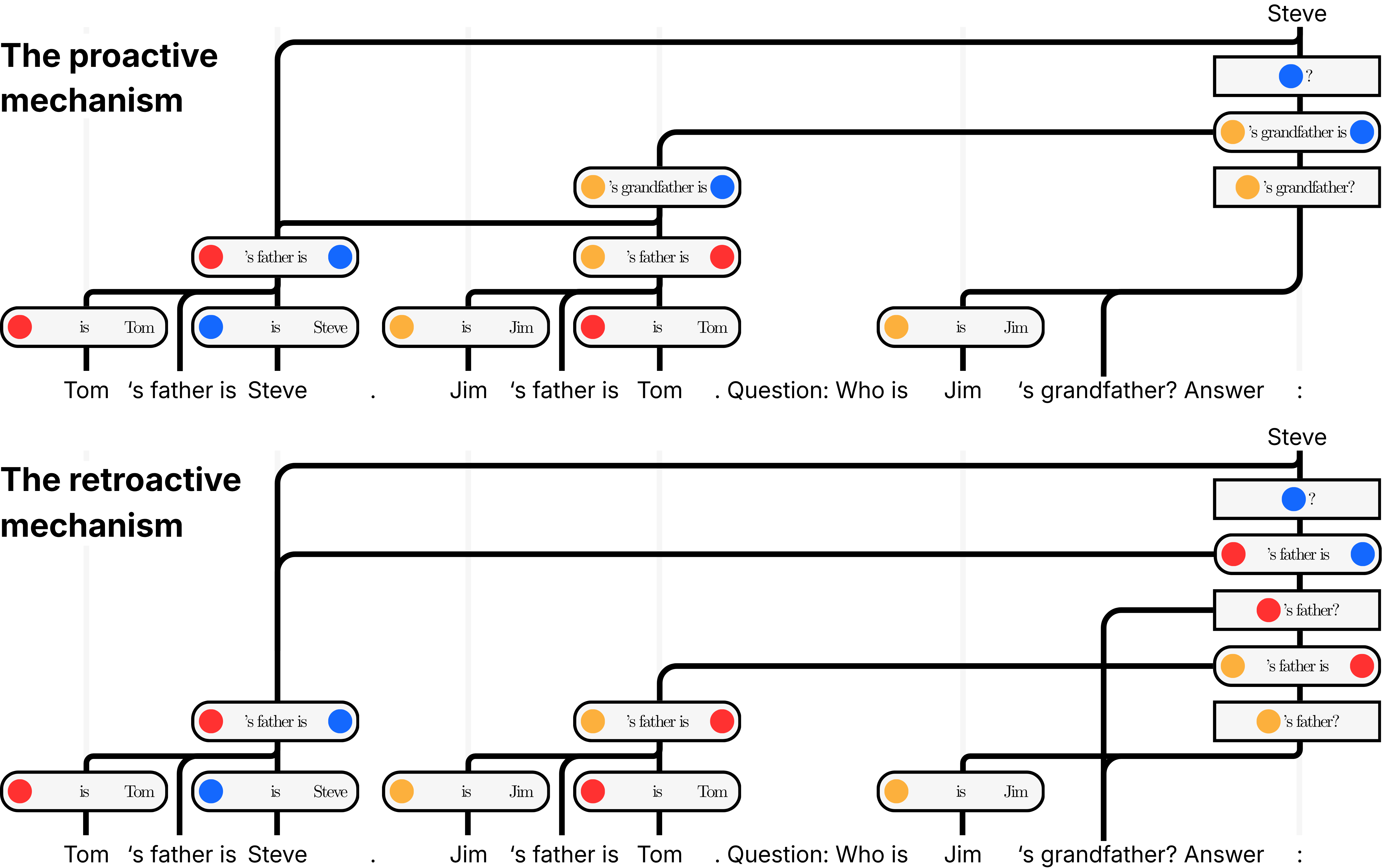}
\end{center}
   \caption{\textbf{How do LMs make compositional inferences?} We identify two mechanisms for doing so. The proactive mechanism forms compositional representations of new information as it is presented in-context, and uses these representations later to make next token predictions. In contrast, the retroactive mechanism reasons latently to make compositional inferences, and uses this immediately to make next token predictions. We describe these mechanisms in detail in Section~\ref{mechanism_breakdown}.
   }
   \label{fig:fig1}
\end{figure}

\rev{The core contribution of this work is to provide evidence for two functionally independent mechanisms that LMs can use to make these kinds of inferences, and to explore the potential reasons why LMs might adopt these strategies.}
The first mechanism, which we refer to as the \emph{proactive mechanism}, is reminiscent of the `world models' perspective of LM in-context learning \citep{li2021implicit, li2022emergent}. Here, the LM proactively composes relations as they are encountered and before this is necessary for predicting the immediate next token (e.g. by representing a full family tree as it processes individual relations). The second mechanism, which we refer to as the \emph{retroactive mechanism}, is reminiscent of `latent reasoning' perspectives of LM inference \citep{biran2024hopping, yang2024large}. Here, the LM retroactively composes relations by reasoning across what is in-context only when it is necessary for predicting the immediate next token, in a manner akin to a vertical chain of thought (i.e. by chaining together a sequence of smaller inferences). 

We propose causal models of both mechanisms (Figure~\ref{fig:fig1}) and use causal interventions to verify their existence within the Llama 3.1 family of models \citep{grattafiori2024llama}, with particular focus on Llama 3.1 405B Instruct (`405B-I').
We find that both mechanisms are independently sufficient for enabling 405B-I to make compositional inferences (Figure~\ref{fig:fig3}), and that we can intervene upon the intermediate variables utilized by each mechanism such that 405B-I's next token predictions change in ways that closely align with the predictions of our causal models (Figure~\ref{fig:fig4}). These experiments demonstrate that 405B-I uses both mechanisms to make compositional inferences, and provide evidence that the proposed mechanisms are a causal abstraction of 405B-I's computations.

We also consider \emph{why} 405B-I uses two functionally independent mechanisms for the same problem. In particular, the proactive mechanism seems redundant when compared to the more flexible retroactive mechanism. We first demonstrate that the proactive mechanism is utilized on the basis of the model's expectations about what its future task will be (Figure~\ref{fig:fig5}A). We then demonstrate that the proactive mechanism can enable the model to make deeper compositional inferences than the retroactive mechanism can make alone, due to the capacity constraints of a 
single token position (Figure~\ref{fig:fig5}B).
Taken together, our results therefore not only highlight that LMs such as 405B-I use two distinct and interpretable mechanisms to make compositional inferences, but also demonstrate that contextual cues can determine when LMs precompute information for downstream inference.

\section{The proactive and retroactive mechanisms}
\label{mechanism_breakdown}


    

    


We begin by describing the proactive and retroactive mechanisms for compositional inference. To make our description easier to follow, we will focus on the `grandfather' inference that we used in the introduction both here and throughout the rest of this paper. Of course, this example represents only one of countless compositional inferences that LMs can make. 
\rev{In Appendix A.3.2 we demonstrate that our mechanisms and experiments generalize to other tasks, and we also discuss their limits.}

Figure~\ref{fig:fig1} illustrates our causal models of the proactive and retroactive mechanisms. Each causal model describes a hierarchy of operations distributed across token positions and model layers. In the rounded boxes, both causal models posit the existence of abstract representations that either associate positional IDs with token values (e.g. `\texttt{\coloredcircle{red} is Tom}' and `\texttt{\coloredcircle{blue} is Steve}'), or mark relationships between pairs of positional IDs (e.g. `\texttt{\coloredcircle{red}'s father is \coloredcircle{blue}}'). 
In the rectangular boxes, both causal models also posit the existence of abstract queries for these representations, such as a query for the token value of \coloredcircle{blue}, `\texttt{\coloredcircle{blue}?}', or a query for the positional ID that represents \coloredcircle{red}'s father, `\texttt{\coloredcircle{red}'s father?}'. Finally, with the black lines, both causal models posit that these abstract representations and queries interact with one another. Lower level representations such as `\texttt{\coloredcircle{red} is Tom}' and `\texttt{\coloredcircle{blue} is Steve}' can inform the construction of higher level representations such as `\texttt{\coloredcircle{red}'s father is \coloredcircle{blue}}', while a query at one token position for `\texttt{\coloredcircle{red}'s father?}' can be addressed by moving the representation `\texttt{\coloredcircle{red}'s father is \coloredcircle{blue}}' from an earlier token position to the querying token position.

These basic mechanisms are inspired by past studies on entity binding, which introduce the ideas of binding IDs \citep{feng2024language}, positional IDs \citep{dai2024representational}, and lookback and `pointer' mechanisms \citep{prakash2026language, gur2026mixing}). We extend these mechanisms to explain how LMs solve compositional inference tasks in two ways:

\textbf{The proactive mechanism.} First, the proactive mechanism posits that LMs can combine multiple representations of relationships between positional IDs, such as `\texttt{\coloredcircle{red}'s father is \coloredcircle{blue}}' and `\texttt{\coloredcircle{myyellow}'s father is \coloredcircle{red}}', into a new representation that specifies an unstated relationship, such as `\texttt{\coloredcircle{myyellow}'s grandfather is \coloredcircle{blue}}'. As the first row of Figure~\ref{fig:fig1} depicts, this occurs as soon as the information necessary for forming this representation is available in-context and before the representation is necessary for generating a next-token prediction. It is in this sense that the mechanism is proactive. When the LM must later generate a token prediction to follow the token sequence ``Who is Jim's grandfather? Answer:", it can then form a query at the final `:' token position for `\texttt{\coloredcircle{myyellow}'s grandfather?}' and directly retrieve `\texttt{\coloredcircle{myyellow}'s grandfather is \coloredcircle{blue}}' from the earlier position. The LM then queries for the token value of `\coloredcircle{blue}' and outputs `Steve' as its next token prediction.

\textbf{The retroactive mechanism.} Second, the retroactive mechanism posits that LMs can successively chain together past evidence at a single token position in order to make a compositional inference. As the second row of Figure~\ref{fig:fig1} illustrates, this occurs on-demand at the token position at which the compositional inference is immediately required to make a next token prediction. In our example, this corresponds to the `:' token. Here, the model forms two successive queries to determine who ``Jim's grandfather" is: first it queries for ``Jim's father" (`\texttt{\coloredcircle{myyellow}'s father?}'), and then it uses the answer to that query to query for Tom's father (`\texttt{\coloredcircle{red}'s father?}'). The model then finally queries for the token value associated with \coloredcircle{blue} and outputs `Steve' as its next token prediction.

\section{Experimental evidence}
\label{experimental_evidence}

Given these descriptions of the proactive and retroactive mechanisms, we now turn to verifying their existence within LMs using a range of causal interventions. We first outline our general approach before discussing two sets of results: evidence for the existence and functional independence of each mechanism, which we explore through causal mediation, and evidence for their reliance on the intermediate variables that we claim they rely on, which we explore through causal abstraction.

\subsection{Methods}
\textbf{Models.} Our main experiments are run on Llama 3.1 405B Instruct (405B-I; \citealp{grattafiori2024llama}) via NDIF\footnote{\url{https://ndif.us/}}\citep{fiotto2025nnsight}. We chose 405B-I because it is the largest and most capable model that we could \rev{initially} access, achieving 100\% next token prediction accuracy on all of our tasks. In Figure~\ref{fig:appendix_othermodels}, Figure~\ref{fig:appendix_othermodels2}, Appendix~\ref{othermodels}, and Appendix~\ref{othermodels2} we also report results for eight other models: Llama 3.1 8B Instruct, Llama 3.1 70B Instruct, \rev{Olmo 3.1 32B Instruct \citep{olmo2025olmo}, Gemma 4 31B Instruct \citep{team2026gemma}, Qwen 3.5 35B A3B \citep{team2025qwen3}, Qwen 3.5 397B A17B, Seed-OSS 36B Instruct \citep{seed2025seed-oss}, and GPT-OSS 20B \citep{agarwal2025gpt}}. \rev{There, we show that for smaller Llama 3.1 instruct models such as 8B and 70B,} the retroactive mechanism can clearly be identified while the proactive mechanism is less pronounced. \rev{For the larger, more recent, and more capable models from other model families such as Olmo 3.1, Qwen 3.5, and Seed-OSS, we find clear evidence for both mechanisms.}

\textbf{Dataset.} We continue to focus on the `grandfather' inference that we introduced in Section~\ref{intro}. Specifically we consider the following slightly more complicated prompt template:

\begin{quote}
\refstepcounter{equation}
\label{prompt_template}

\noindent
\begin{minipage}[c]{0.9\linewidth}
\small

Use the following information to answer a question. Answer with a single word.

\medskip

Information: \texttt{\{male\_3\}}'s mother is \texttt{\{female\_1\}}.
\texttt{\{male\_3\}}'s father is \texttt{\{male\_4\}}.
\texttt{\{male\_1\}}'s mother is \texttt{\{female\_0\}}.
\texttt{\{male\_1\}}'s father is \texttt{\{male\_2\}}.
\texttt{\{male\_0\}}'s father is \texttt{\{male\_1\}}.

\medskip

Question: Who is \texttt{\{male\_0\}}'s grandfather?

Answer:
\end{minipage}
\hfill
\makebox[0pt][l]{\hspace{0.3cm}(\theequation)}
\end{quote}

This prompt template includes two premises for the compositional inference alongside three distractor premises that are not necessary for answering the question. Its correct next token prediction is always `\{\texttt{male\_2}\}'. Tokens such as `\{\texttt{male\_2}\}' and `\{\texttt{female\_0}\}' represent slots for real single-token names; we instantiate prompts from this template by sampling from a list of 135 male names and 44 female names. The full name lists are available in Appendix~\ref{extendedmethods}. For all experiments, we filter out instances of this prompt where the LM under question does not predict `\{\texttt{male\_2}\}' as its next token prediction for the source prompt, as well as instances where it predicts `\{\texttt{male\_2}\}' as its next token prediction for the target prompt. For 405B-I this represents less than 1$\%$ of prompts; a small minority. We sample 100 instantiations of this prompt for each of our experiments.

We use this template because it allows us to design counterfactual prompts that clearly delineate between the proactive and retroactive mechanisms. We shall explore these counterfactuals in the coming sections. The inclusion of multiple distractors also makes it less likely that our LMs can respond to the prompt by relying on other simple heuristics. Although we focus on this single prompt template in our main text, we also verify our analyses on a wide range of other tasks in Appendix~\ref{othertasks}. We find that the results for all tasks are consistent with our core analysis here.

\textbf{Experiments.} Our experiments rely on the framework of causal abstraction \citep{geiger2024causalabstractiontheoreticalfoundation}, which we describe in greater detail in Appendix~\ref{appendix/causalabstraction}. Broadly, we use activation patching at the residual stream. Doing so using carefully designed pairs of `source' and `target' prompts allows us to verify the causal models that we describe in Section~\ref{mechanism_breakdown}. This is because our causal models posit the existence of specific representations within the residual stream, and therefore predict specific behavioral outcomes when these representations are removed, added, or altered via patches to it. 

\subsection{The existence and functional independence of the proactive mechanism}
\label{proactive_existence}

\begin{figure}[t]
\begin{center}
   \includegraphics[width=\linewidth]{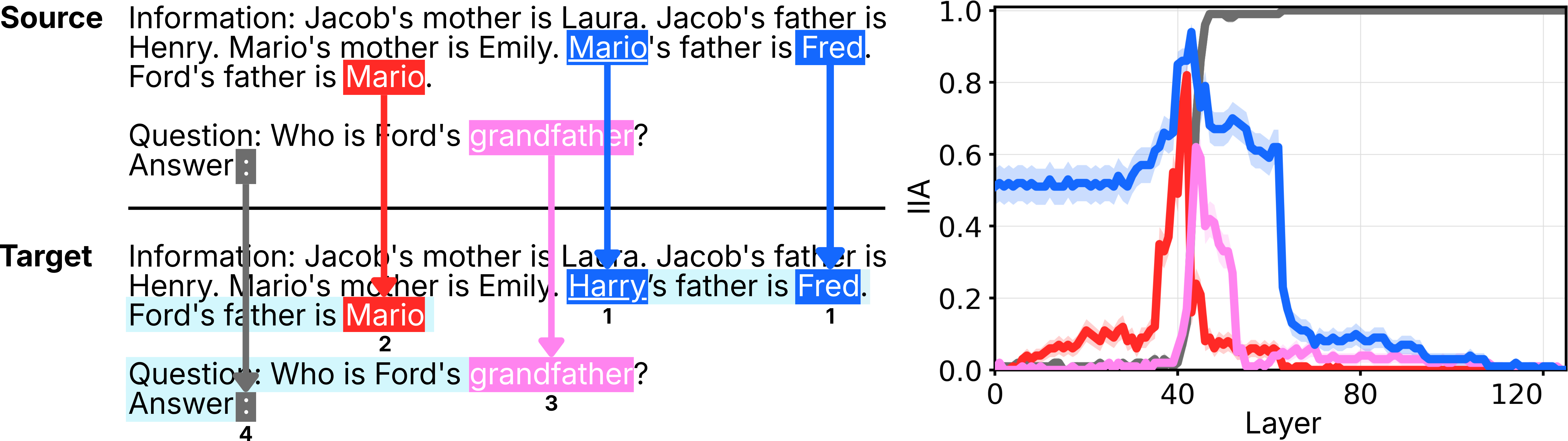}
\end{center}
   \caption{{\bf Evidence for the existence and functional independence of the proactive and retroactive mechanisms.} Left: a specific instantiation of the prompt template. Right: IIA as a function of intervention layer across 100 instantiations of this template. Ribbons display SEM. Source and target prompts differ at the underlined token. Three activation patching experiments are shown. Light blue tokens are frozen for the blue patch only. There, we find that 405B-I can make a compositional inference retroactively and without the ability to reason proactively. In the red and pink patches we find that it can make the same inference proactively and without the ability to reason retroactively. The gray patch demonstrates that this occurs immediately before final outputs are determined.}
   \label{fig:fig3}
\end{figure}

We first use the activation patching experiment illustrated in red and pink in Figure~\ref{fig:fig3} to verify the existence and functional independence of the proactive mechanism. This experiment uses our base prompt template~\ref{prompt_template} as the source prompt and constructs from it a target prompt that swaps the second occurrence of `\texttt{\{male\_1\}}' for `\texttt{\{male\_5\}}' (the underlined token in the left panel of Figure~\ref{fig:fig3}). 

Modifying this token gives us a source prompt where the premise information is sufficient for inferring that the answer should be `\texttt{\{male\_2\}}' and a target prompt where the premise information is insufficient for inferring any answer at all. The specific prediction of our causal model for the proactive mechanism is that the third `\texttt{\{male\_1\}}' token in prompt template~\ref{prompt_template} (the token highlighted in red in Figure~\ref{fig:fig3}), should hold a representation that attributes the positional ID associated with `\texttt{\{male\_2\}}' as the grandfather of the positional ID associated with`\texttt{\{male\_0\}}'. 
Patching from source to target at this token position should therefore drive 405B-I to predict `\texttt{\{male\_2\}}' as the next token prediction for the target prompt. This is because the model can answer the question using the patched-in representation even though the target prompt does not itself contain any information to support a prediction.

\textbf{Result.} As Figure~\ref{fig:fig3} demonstrates, we find two token positions where patching from source to target drives 405B-I to predict `\texttt{\{male\_2\}}' while processing the target prompt: one at the third `\texttt{\{male\_1\}}' token, highlighted in red, and another at the `grandfather' token, highlighted in pink. Interchange intervention accuracy (IIA) peaks at layer 42 for the former and at layer 45 for the latter. In Appendix~\ref{appendix/proactive54}, we explain why the representation at the latter is likely a copy of the former.

This result demonstrates that there are proactive representations that can drive 405B-I to predict `\texttt{\{male\_2\}}' as the answer to a query that is not supported by the raw input and hence is not possible under the retroactive mechanism. It therefore also demonstrates the functional independence of the proactive mechanism, as the patch from source to target solely affects our causal model of the proactive mechanism and not the retroactive mechanism. As we note in Appendix~\ref{appendix/extendedresults/attributeenrichment}, it cannot be explained by the third `\texttt{\{male\_1\}}' token storing both retroactive relations.

\begin{figure}[p]
\begin{center}
   \includegraphics[width=\linewidth]{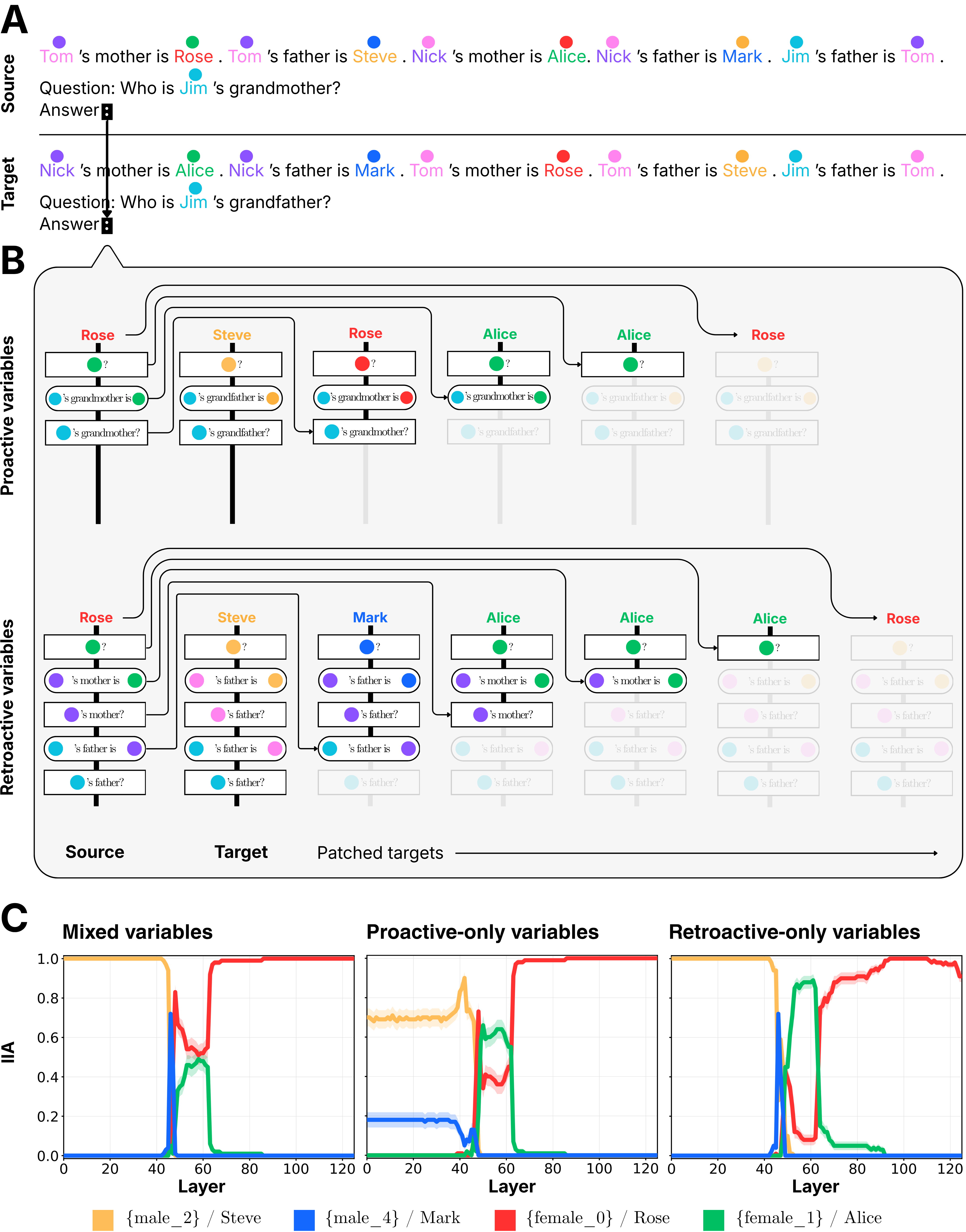}
\end{center}
   \caption{{\bf Evidence for the intermediate variables of the proactive and retroactive mechanisms.} \textbf{A)} One instantiation of our source and target prompts for this experiment. Colored circles mark positional IDs and colored words mark the token values associated with these IDs in the target prompt. Patching occurs at the final `:' token. \textbf{B)} Our causal models for the proactive (top row) and retroactive (bottom row) mechanisms posit that the LM will hold different intermediate variables while processing the `:' token of the source (column 1) and target (column 2) prompts. They therefore predict that patching from source to target at increasing layers of the LM should drive it to produce a specific pattern of changing next token predictions (the colors of the names from the second column onward). \textbf{C)} Running this experiment produces behavior that is highly consistent with these predictions. Further details on the proactive-only and retroactive-only variables experiments are available in Appendix~\ref{appendix/doublepatching}.}
   \label{fig:fig4}
\end{figure}

\subsection{The existence and functional independence of the retroactive mechanism}
\label{retroactive_existence}

We next use the activation patching experiment illustrated in blue in Figure~\ref{fig:fig3} to verify the existence and functional independence of the retroactive mechanism. This experiment uses source and target prompts that are identical to the prompts that we use for the proactive experiment in Section~\ref{proactive_existence}. Here, however, we simultaneously patch at two token positions, the second occurrence of `\texttt{\{male\_1\}}' and the first occurrence of `\texttt{\{male\_2\}}', and freeze all other positions aside from the final position. We freeze tokens via a self-patch where all layers of 405B-I's residual stream are patched back into itself while it is processing the target prompt. This allows us to remove any effect that the patch from source to target has on token positions other than the final `:' token.

Under the retroactive hypothesis, the final `:' token does not rely on intermediate representations that are formed at the frozen token positions and that therefore do not exist in the patched target run. The patched target run is thus answerable only via the retroactive rather than proactive mechanism.

\textbf{Result.} As Figure~\ref{fig:fig3} demonstrates, this patching setup drives 405B-I to predict `\texttt{\{male\_2\}}' as its next token prediction if the patch occurs at early layers of the model. The effect peaks at layer 43 with an IIA of approximately 0.94. This indicates that the LM can make a compositional inference at the final `:' token position even if none of the tokens before it had access to the information needed to make that inference. This result is therefore evidence for the existence of the retroactive mechanism. It also supports the functional independence of the retroactive mechanism, as it is not possible for proactive representations to be driving this effect.

\subsection{The intermediate variables of the proactive and retroactive mechanisms}
\label{intermediate variables}

Our experiments in Sections~\ref{proactive_existence} and \ref{retroactive_existence} support the conclusion that the proactive and retroactive mechanisms each exist and are functionally independent. However, they do not provide strong evidence for \emph{how} either mechanism works. As Figure~\ref{fig:fig1} illustrates, our causal model of the proactive mechanism makes the explicit claim that at the final `:' token an LM will query for `\texttt{\coloredcircle{myyellow}'s grandfather?}', retrieve a representation that `\texttt{\coloredcircle{myyellow}'s grandfather is \coloredcircle{blue}}', query for `\texttt{\coloredcircle{blue}?}', and then retrieve `Steve' as its next token prediction. Likewise, our model of the retroactive mechanism makes the explicit claim that the LM will query for `\texttt{\coloredcircle{myyellow}'s father?}', retrieve a representation that `\texttt{\coloredcircle{myyellow}'s father is \coloredcircle{red}}', query for `\texttt{\coloredcircle{red}'s father?}', retrieve a representation that `\texttt{\coloredcircle{red}'s father is \coloredcircle{blue}}', query for `\texttt{\coloredcircle{blue}?}', and then finally retrieve `Steve' as its next token prediction. In this section, we identify and intervene upon these intermediate variables.

This experiment is illustrated in Figure~\ref{fig:fig4}A. Here, we use prompt template~\ref{prompt_template} as our target prompt. For our source prompt, we construct a variation of prompt template~\ref{prompt_template} where we swap the positions of the first and second premises with the positions of the third and fourth premises. We also change the query from `grandfather' to `grandmother'. As the first two columns of Figure~\ref{fig:fig4}B demonstrate, this produces a setup where our causal model of the proactive mechanism predicts different intermediate variables at every equivalent layer of the LM's internal stack at the final `:' token and between the source and target prompts. Our model of the retroactive mechanism also predicts different intermediate variables at all but the early layers of the LM's internal stack. Patching layer by layer from source to target at the `:' token position should therefore allow us to individually modify these variables. Because we are modifying specific variables and not \emph{all} variables, doing so should then produce follow-on effects that change LM predictions in observable and predictable ways. We illustrate these effects from the third column onward in Figure~\ref{fig:fig4}B. As we patch from source to target at increasing layers of the `:' token position, the proactive mechanism should drive the LM to predict `\textcolor{myyellow}{\texttt{\{male\_2\}}}', then `\textcolor{red}{\texttt{\{female\_0\}}}', then `\textcolor{mygreen}{\texttt{\{female\_1\}}}', and finally `\textcolor{red}{\texttt{\{female\_0\}}}' again. In contrast, the retroactive mechanism should drive the LM to predict `\textcolor{myyellow}{\texttt{\{male\_2\}}}', then `\textcolor{blue}{\texttt{\{male\_4\}}}', then `\textcolor{mygreen}{\texttt{\{female\_1\}}}', and finally `\textcolor{red}{\texttt{\{female\_0\}}}'.

{\bf Result.} Figure~\ref{fig:fig4}C demonstrates that these effects are precisely what we see when we run this patching experiment. When we naively patch from source to target at the `:' token (labeled `mixed variables' in Figure~\ref{fig:fig4}C), we observe effects that are consistent with the predictions of \emph{both} the proactive and retroactive mechanisms: namely, an initial period where `\textcolor{myyellow}{\texttt{\{male\_2\}}}' occupies the highest IIA followed by a brief spike in IIA for `\textcolor{blue}{\texttt{\{male\_4\}}}', another spike in IIA for `\textcolor{red}{\texttt{\{female\_0\}}}', a spike for `\textcolor{mygreen}{\texttt{\{female\_1\}}}', and a final period where `\textcolor{red}{\texttt{\{female\_0\}}}' maintains ceiling IIA. This suggests that 405B-I relies on both mechanisms simultaneously. To isolate the intermediate variables of each mechanism, we use a combination of the intervention described here and the `freezing' intervention described in Section~\ref{retroactive_existence} so that the necessary information is only available to one of the mechanisms (we provide more details on these `double source' interventions in Appendix~\ref{appendix/doublepatching}).
The results of these experiments, shown as `proactive-only variables' and `retroactive-only variables' in Figure~\ref{fig:fig4}C, are even more clearly aligned with the predictions of each mechanism. Our results are therefore not only consistent with the existence and functional independence of the two mechanisms, but also with their specific intermediate variables. This also pushes back against alternate accounts of the proactive patch-in experiment, which we discuss in Appendix~\ref{appendix/extendedresults/attributeenrichment}.

\section{Why think proactively?}
\label{whytwo}

\begin{figure}[t]
\begin{center}
   \includegraphics[width=\linewidth]{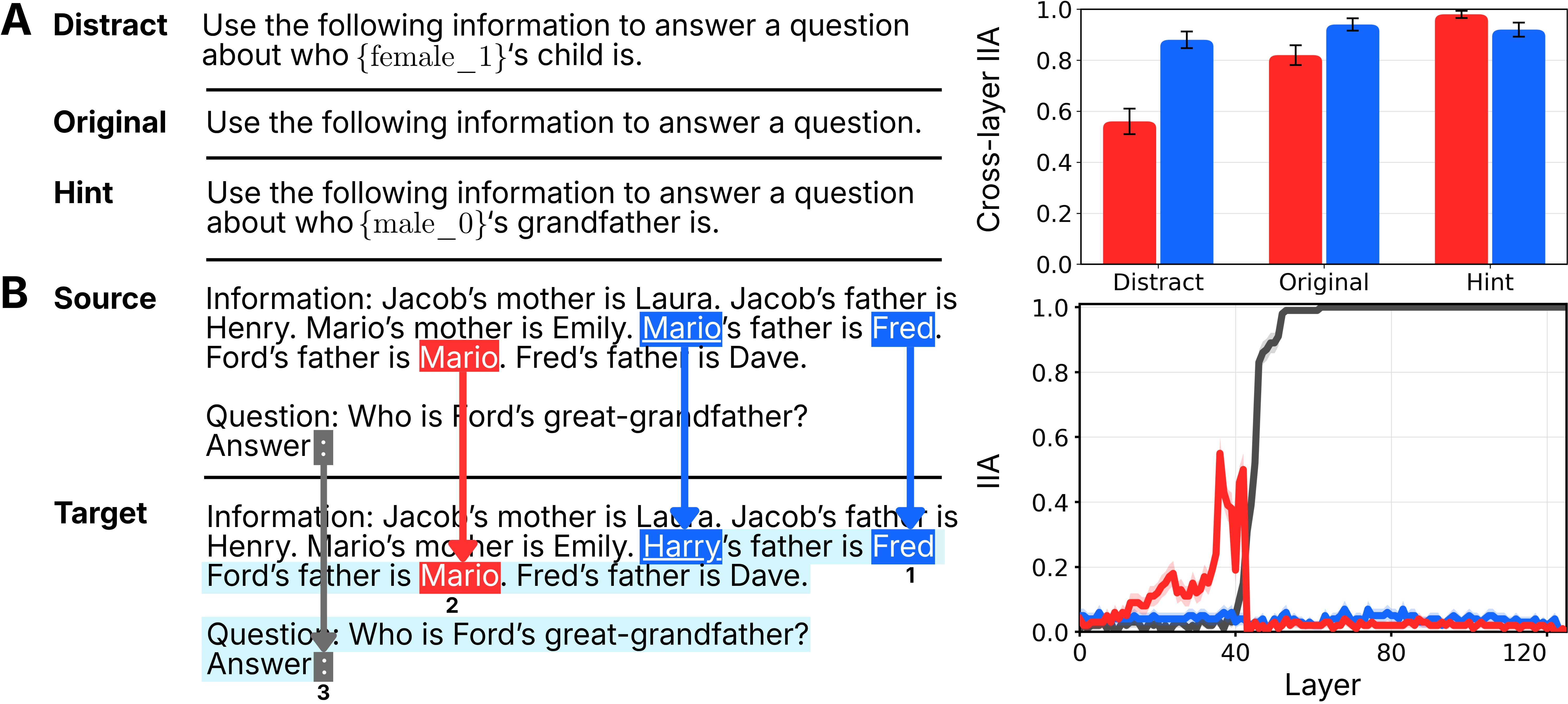}
\end{center}
   \caption{\textbf{Proactive representations are used rationally and support deeper compositions.} \textbf{A)} Left: three different preambles that we use for our proactive patch-in experiment from Section~\ref{proactive_existence} (red) and our retroactive patch-in experiment from Section~\ref{retroactive_existence} (blue). All experiments ultimately ask the same question about who \texttt{\{male\_0\}}'s grandfather is. Right: giving 405B-I a distraction or a hint before giving it the information leads to large changes in the effectiveness of the proactive patch-in (red) but not the retroactive patch-in experiment (blue). \textbf{B)} Left: an expansion of our patch-in experiment that requires an inference about \texttt{\{male\_0\}}'s great-grandfather. Right: patching in the proactive representation for \texttt{\{male\_0\}}'s grandfather can enable this inference when the information is insufficient (red), but enabling the retroactive mechanism does not (blue).
   }
   \label{fig:fig5}
\end{figure}

We have thus far demonstrated that 405B-I uses both a proactive and a retroactive mechanism to solve our compositional inference task. This is surprising given that the retroactive mechanism seems so much more flexible than the proactive mechanism: to make inferences proactively, 405B-I must anticipate an unbounded space of potential future inferences, but to make inferences retroactively, it must only attend to what is already at hand. If both mechanisms achieve the same outcome, then why should an LM ever make inferences proactively?

\rev{We adopt a resource rational lens to explore one potential answer to this question.}
First, we demonstrate that proactive representations are utilized by 405B-I on the basis of expected utility: given small alterations to the prompt for our grandfather inference task, we find that we can manipulate the extent to which our proactive patch-in experiment from Section~\ref{proactive_existence} has an effect (Figure~\ref{fig:fig5}A). Second, we demonstrate that proactive representations can allow 405B-I to accomplish tasks that require greater computational depth: given limited processing capacity at any single token position of the underlying transformer, proactive representations allow sub-computations to be offloaded to earlier token positions (Figure~\ref{fig:fig5}B). Together, these experiments \rev{suggest} that 405B-I uses context to determine whether to proactively precompute information that enables it to perform more complex tasks.

\subsection{Proactive representations are used rationally}

We first demonstrate that 405B-I's tendency to use the proactive mechanism is influenced by its expectations about what task it will be asked to accomplish and therefore what is useful to proactively compute. We manipulate these expectations by modifying the instructions that we provide the model. Specifically, we create variants of prompt template~\ref{prompt_template}'s preamble `Use the following information to answer a question'. As we illustrate in the left panel of Figure~\ref{fig:fig5}A, we create one variation that distracts from what the question will eventually be (`answer a question about who \texttt{\{female\_1\}}'s child is.'). We create another variation that hints at what the question will be (`answer a question about who \texttt{\{male\_0\}}'s grandfather is.'). If 405B-I's expectations about the task influence its likelihood of using the proactive mechanism, then these modifications should affect the proactive patch-in experiment from Section~\ref{proactive_existence} but not the retroactive patch-in experiment from Section~\ref{retroactive_existence}. 

\textbf{Result.} The right panel of Figure~\ref{fig:fig5}A shows that this is true: for the proactive patch-in experiment, cross-layer IIA (the proportion of prompts where `\texttt{\{male\_2\}}' was the top prediction for at least one intervened layer) falls from 0.82 to 0.56 when we use the distraction preamble but rises to 0.98 when we use the hint preamble. In contrast, cross-layer IIA remains relatively stable at 0.88, 0.94, and 0.92 for the retroactive experiment. The utility of the proactive mechanism is thus clearly affected by the preambles that we provide 405B-I in a way that the retroactive mechanism is not.

\subsection{Proactive representations \rev{can} make deeper tasks possible}
\label{deeper}

Finally, we consider a patching experiment that extends prompt template~\ref{prompt_template} by adding a sixth premise, `\texttt{\{male\_2\}}'s father is \texttt{\{male\_6\}}.' and changing the query to be for `\texttt{\{male\_0\}}'s great-grandfather' rather than `\texttt{\{male\_0\}}'s grandfather'. An example of this extended prompt is shown in the left panel of Figure~\ref{fig:fig5}. To generate a source and target prompt, we maintain the same manipulation as before where we change the second occurrence of the `\texttt{\{male\_1\}}' token such that the source prompt is sufficient while the target prompt is insufficient for answering the question.

This extension allows us to examine whether 405B-I relies upon the proactive mechanism, the retroactive mechanism, or both mechanisms to solve this harder `3-hop' inference task. If 405B-I relies upon a proactive representation that `\texttt{\{male\_0\}}'s grandfather is \texttt{\{male\_2\}}' in order to infer who `\texttt{\{male\_0\}}'s great-grandfather' is, then the same patch as in Section~\ref{proactive_existence} (and shown in red in Figure~\ref{fig:fig5}) should enable 405B-I to predict `\texttt{\{male\_6\}}' as its output under the target prompt. If 405B-I relies upon the retroactive mechanism to infer at the final `:' token position who `\texttt{\{male\_0\}}'s great-grandfather' is, then the same patch as in Section~\ref{retroactive_existence} (and shown in blue in Figure~\ref{fig:fig5}) should enable 405B Instruct to predict `\texttt{\{male\_6\}}' as its output under the target prompt.

\textbf{Result.} As the right panel of Figure~\ref{fig:fig5} demonstrates, the proactive patch-in experiment can drive 405B-I to predict `\texttt{\{male\_6\}}' under the target prompt while the retroactive patch-in experiment has largely no effect on its likelihood to predict `\texttt{\{male\_6\}}' under the same prompt. This suggests that 405B-I can build upon a proactive representation of the 2-hop grandfather inference in order to make a 3-hop great-grandfather inference. In contrast, it does not seem capable of making the 3-hop inference by using only the retroactive mechanism at the final token position. Thus, one function of the proactive mechanism may be that it allows LMs to make deeper inferences with limited resources than they might otherwise be able to make with the retroactive mechanism alone.
\section{Related work}
\textbf{Entity binding.} We view this work first and foremost as an extension of the literature on LM mechanisms for entity binding. Compositional inference is a distinct task that sits downstream of entity binding, but the mechanisms we present here build on the ideas of positional IDs \citep{feng2024language, dai2024representational} and lookbacks \citep{prakash2026language, gur2026mixing} from past studies on entity binding. In particular, we extend the idea that positional IDs can be used to bind pairs of tokens by demonstrating that they can also be used to mark semantic relationships, inform the construction of higher-order representations, and enable multi-step reasoning. 

\textbf{World models and multi-hop reasoning.} Our proactive mechanism connects with past work that examines whether LMs (and transformers more broadly) form `world models' that proactively track the implicit state of what is specified in-context \citep{li2021implicit, li2022emergent, tang2026language}. Our retroactive mechanism also connects with past work that studies how LMs perform latent multi-hop reasoning \citep{biran2024hopping, yang2024large, yao2025language, yu2025back, lindsey2025biology}. \citet{guo2025llms} in particular study a task setting similar to ours, \rev{but} with much smaller finetuned LMs and toy transformers that lead them to different conclusions. \rev{We add to  \citeauthor{guo2025llms}'s initial exploration of this topic by studying much larger and more capable LMs, by embedding our study within a broader causal abstraction framework for interpretability, and by demonstrating the existence of the proactive and retroactive mechanisms.} 

In broader terms, our work also connects with both classic \citep{plotkin1975call} and recent \citep{sen2026llms} ideas about eager and lazy computation. Our work unifies these perspectives by demonstrating that both can be operative for the same task. Further, it extends the world models perspective by proposing a concrete specification for how, when, and why proactive representations are formed, and it differs from existing multi-hop reasoning work by examining multi-hop inferences about novel in-context information rather than factual recall that relies on in-weights knowledge.

\textbf{Causal mediation and abstraction.} Our work builds on a tradition of causal approaches to interpretability \citep{mueller2025mib,mueller-etal-2026-quest}. In particular, our approach to verifying the existence of the proactive and retroactive mechanisms is based on a causal mediation analysis \citep{vig2020causal, wang2022interpretability, meng2022locating}, while our approach to verifying the intermediate variables of both mechanisms is based on causal abstraction \citep{geiger2021causal, geiger2024causalabstractiontheoreticalfoundation, prakash2026language, gur2026mixing}. Our work demonstrates how these approaches can continue to bear fruit in our collective efforts to understanding the internal computations of LMs.
\section{Conclusion}

In this work we present two mechanisms that allow LMs such as Llama 3.1 405B Instruct can use to make compositional inferences. We demonstrate that each mechanism is functionally independent, and that each mechanism utilizes intermediate variables that we can causally intervene upon. We further demonstrate that 405B Instruct utilizes the proactive mechanism rationally -- it is more likely to use proactive representations when its context indicates that they will be useful, and its use of proactive representations enables it to make deeper inferences than what the retroactive mechanism can support on its own. In summary, our work here sheds light on the emergent symbolic machinery that powers a fundamental primitive of LM reasoning abilities, and \rev{provides a potential characterization of its duality} as a rational adaptation to task demands and capacity constraints.

\subsection*{AI use statement}
Experiment code was written with the assistance of GPT-5.6 Sol, GPT-6 Astra, and Opus 5.5 and then human verified. We also occasionally used ChatGPT to help with literature review. The token lists that we sampled from to generate instances of our prompt templates were also created in ChatGPT. Aside from these three use cases, all ideas, writing, and figures were human generated.

\subsection*{Acknowledgments}
We direct enormous gratitude towards the team at NDIF
for building and maintaining the compute infrastructure that made this work possible.


\bibliography{iclr2027_conference}

@inproceedings{prakash2026language,
  title={Language models use lookbacks to track beliefs},
  author={Prakash, Nikhil and Shapira, Natalie and Sen Sharma, Arnab and Riedl, Christoph and Belinkov, Yonatan and Shaham, Tamar and Bau, David and Geiger, Atticus},
  booktitle={International Conference on Learning Representations},
  volume={2026},
  pages={7657--7694},
  year={2026}
}

@article{geiger2024causalabstractiontheoreticalfoundation,
  author  = {Atticus Geiger and Duligur Ibeling and Amir Zur and Maheep Chaudhary and Sonakshi Chauhan and Jing Huang and Aryaman Arora and Zhengxuan Wu and Noah Goodman and Christopher Potts and Thomas Icard},
  title   = {Causal Abstraction: A Theoretical Foundation for Mechanistic Interpretability},
  journal = {Journal of Machine Learning Research},
  volume  = {26},
  number  = {83},
  pages   = {1--64},
  year    = {2025},
}

@article{mueller-etal-2026-quest,
    title = "The Quest for the Right Mediator: Surveying Mechanistic Interpretability for {NLP} Through the Lens of Causal Mediation Analysis",
    author = "Mueller, Aaron  and
      Brinkmann, Jannik  and
      Li, Millicent  and
      Marks, Samuel  and
      Pal, Koyena  and
      Prakash, Nikhil  and
      Rager, Can  and
      Sankaranarayanan, Aruna  and
      Sen Sharma, Arnab  and
      Sun, Jiuding  and
      Todd, Eric  and
      Bau, David  and
      Belinkov, Yonatan",
    journal = "Computational Linguistics",
    volume = "52",
    number = "1",
    month = mar,
    year = "2026",
    address = "Cambridge, MA",
    publisher = "MIT Press",
    url = "https://aclanthology.org/2026.cl-1.10/",
    doi = "10.1162/coli.a.572",
    pages = "331--378",
}

@inproceedings{gur2026mixing,
  title={Mixing mechanisms: How language models retrieve bound entities in-context},
  author={Gur-Arieh, Yoav and Geva, Mor and Geiger, Atticus},
  booktitle={International Conference on Learning Representations},
  volume={2026},
  pages={27757--27786},
  year={2026}
}

@inproceedings{feng2024language,
  title={How do language models bind entities in context?},
  author={Feng, Jiahai and Steinhardt, Jacob},
  booktitle={International Conference on Learning Representations},
  volume={2024},
  pages={36391--36413},
  year={2024}
}

@inproceedings{dai2024representational,
  title={Representational analysis of binding in language models},
  author={Dai, Qin and Heinzerling, Benjamin and Inui, Kentaro},
  booktitle={Proceedings of the 2024 Conference on Empirical Methods in Natural Language Processing},
  pages={17468--17493},
  year={2024}
}

@article{grattafiori2024llama,
  title={The llama 3 herd of models},
  author={Grattafiori, Aaron and Dubey, Abhimanyu and Jauhri, Abhinav and Pandey, Abhinav and Kadian, Abhishek and Al-Dahle, Ahmad and Letman, Aiesha and Mathur, Akhil and Schelten, Alan and Vaughan, Alex and others},
  journal={arXiv preprint arXiv:2407.21783},
  year={2024}
}

@inproceedings{fiotto2025nnsight,
  title={Nnsight and ndif: Democratizing access to open-weight foundation model internals},
  author={Fiotto-Kaufman, Jaden and Loftus, Alexander and Todd, Eric and Brinkmann, Jannik and Pal, Koyena and Troitskii, Dmitrii and Ripa, Michael and Belfki, Adam and Rager, Can and Juang, Caden and others},
  booktitle={International Conference on Learning Representations},
  volume={2025},
  pages={92337--92370},
  year={2025}
}

@inproceedings{sen2026llms,
  title={Llms process lists with general filter heads},
  author={Sen Sharma, Arnab and Rogers, Giordano and Shapira, Natalie and Bau, David},
  booktitle={International Conference on Learning Representations},
  volume={2026},
  pages={63227--63263},
  year={2026}
}

@inproceedings{li2021implicit,
  title={Implicit representations of meaning in neural language models},
  author={Li, Belinda Z and Nye, Maxwell and Andreas, Jacob},
  booktitle={Proceedings of the 59th annual meeting of the Association for Computational Linguistics and the 11th international joint conference on natural language processing (Volume 1: Long papers)},
  pages={1813--1827},
  year={2021}
}

@article{li2022emergent,
  title={Emergent world representations: Exploring a sequence model trained on a synthetic task},
  author={Li, Kenneth and Hopkins, Aspen K and Bau, David and Vi{\'e}gas, Fernanda and Pfister, Hanspeter and Wattenberg, Martin},
  journal={arXiv preprint arXiv:2210.13382},
  year={2022}
}

@inproceedings{biran2024hopping,
  title={Hopping too late: Exploring the limitations of large language models on multi-hop queries},
  author={Biran, Eden and Gottesman, Daniela and Yang, Sohee and Geva, Mor and Globerson, Amir},
  booktitle={Proceedings of the 2024 Conference on Empirical Methods in Natural Language Processing},
  pages={14113--14130},
  year={2024}
}

@inproceedings{yu2025back,
  title={Back attention: Understanding and enhancing multi-hop reasoning in large language models},
  author={Yu, Zeping and Belinkov, Yonatan and Ananiadou, Sophia},
  booktitle={Proceedings of the 2025 Conference on Empirical Methods in Natural Language Processing},
  pages={11268--11283},
  year={2025}
}

@inproceedings{yang2024large,
  title={Do large language models latently perform multi-hop reasoning?},
  author={Yang, Sohee and Gribovskaya, Elena and Kassner, Nora and Geva, Mor and Riedel, Sebastian},
  booktitle={Proceedings of the 62nd Annual Meeting of the Association for Computational Linguistics (Volume 1: Long Papers)},
  pages={10210--10229},
  year={2024}
}

@inproceedings{yao2025language,
  title={Language models can learn implicit multi-hop reasoning, but only if they have lots of training data},
  author={Yao, Yuekun and Du, Yupei and Zhu, Dawei and Hahn, Michael and Koller, Alexander},
  booktitle={Proceedings of the 2025 Conference on Empirical Methods in Natural Language Processing},
  pages={9695--9713},
  year={2025}
}

@article{guo2025llms,
  title={How do llms perform two-hop reasoning in context?},
  author={Guo, Tianyu and Zhu, Hanlin and Zhang, Ruiqi and Jiao, Jiantao and Mei, Song and Jordan, Michael I and Russell, Stuart},
  journal={arXiv preprint arXiv:2502.13913},
  year={2025}
}

@article{tang2026language,
  title={Do Language Models Track Entities Across State Changes?},
  author={Tang, Zilu and Zhao, Qiao and Franco, Gabriel and Wijaya, Derry and Mueller, Aaron and Schuster, Sebastian and Kim, Najoung},
  journal={arXiv preprint arXiv:2605.30233},
  year={2026}
}

@article{mueller2025mib,
  title={MIB: A mechanistic interpretability benchmark},
  author={Mueller, Aaron and Geiger, Atticus and Wiegreffe, Sarah and Arad, Dana and Arcuschin, Iv{\'a}n and Belfki, Adam and Chan, Yik Siu and Fiotto-Kaufman, Jaden and Haklay, Tal and Hanna, Michael and others},
  journal={arXiv preprint arXiv:2504.13151},
  year={2025}
}

@article{fodor1988connectionism,
  title={Connectionism and cognitive architecture: A critical analysis},
  author={Fodor, Jerry A and Pylyshyn, Zenon W},
  journal={Cognition},
  volume={28},
  number={1-2},
  pages={3--71},
  year={1988},
  publisher={Elsevier}
}

@article{lake2016building,
  title={Building machines that learn and think like people},
  author={Lake, Brenden M and Ullman, Tomer D and Tenenbaum, Joshua B and Gershman, Samuel J},
  journal={arXiv preprint arXiv:1604.00289},
  year={2016}
}

@inproceedings{kim2023entity,
  title={Entity tracking in language models},
  author={Kim, Najoung and Schuster, Sebastian},
  booktitle={Proceedings of the 61st Annual Meeting of the Association for Computational Linguistics (Volume 1: Long Papers)},
  pages={3835--3855},
  year={2023}
}

@inproceedings{sinha2019clutrr,
  title={CLUTRR: A diagnostic benchmark for inductive reasoning from text},
  author={Sinha, Koustuv and Sodhani, Shagun and Dong, Jin and Pineau, Joelle and Hamilton, William L},
  booktitle={Proceedings of the 2019 Conference on Empirical Methods in Natural Language Processing and the 9th International Joint Conference on Natural Language Processing (EMNLP-IJCNLP)},
  pages={4506--4515},
  year={2019}
}

@article{geiger2021causal,
  title={Causal abstractions of neural networks},
  author={Geiger, Atticus and Lu, Hanson and Icard, Thomas and Potts, Christopher},
  journal={Advances in neural information processing systems},
  volume={34},
  pages={9574--9586},
  year={2021}
}

@article{brown2020language,
  title={Language models are few-shot learners},
  author={Brown, Tom and Mann, Benjamin and Ryder, Nick and Subbiah, Melanie and Kaplan, Jared D and Dhariwal, Prafulla and Neelakantan, Arvind and Shyam, Pranav and Sastry, Girish and Askell, Amanda and others},
  journal={Advances in neural information processing systems},
  volume={33},
  pages={1877--1901},
  year={2020}
}

@article{garg2022can,
  title={What can transformers learn in-context? a case study of simple function classes},
  author={Garg, Shivam and Tsipras, Dimitris and Liang, Percy S and Valiant, Gregory},
  journal={Advances in neural information processing systems},
  volume={35},
  pages={30583--30598},
  year={2022}
}

@article{vig2020causal,
  title={Causal mediation analysis for interpreting neural nlp: The case of gender bias},
  author={Vig, Jesse and Gehrmann, Sebastian and Belinkov, Yonatan and Qian, Sharon and Nevo, Daniel and Sakenis, Simas and Huang, Jason and Singer, Yaron and Shieber, Stuart},
  journal={arXiv preprint arXiv:2004.12265},
  year={2020}
}

@article{meng2022locating,
  title={Locating and editing factual associations in gpt},
  author={Meng, Kevin and Bau, David and Andonian, Alex and Belinkov, Yonatan},
  journal={Advances in neural information processing systems},
  volume={35},
  pages={17359--17372},
  year={2022}
}

@article{wang2022interpretability,
  title={Interpretability in the wild: a circuit for indirect object identification in GPT-2 small},
  author={Wang, Kevin and Variengien, Alexandre and Conmy, Arthur and Shlegeris, Buck and Steinhardt, Jacob},
  journal={arXiv preprint arXiv:2211.00593},
  year={2022}
}

@article{plotkin1975call,
  title={Call-by-name, call-by-value and the $\lambda$-calculus},
  author={Plotkin, Gordon D.},
  journal={Theoretical computer science},
  volume={1},
  number={2},
  pages={125--159},
  year={1975},
  publisher={Elsevier}
}

@inproceedings{zhang2024towards,
  title={Towards best practices of activation patching in language models: Metrics and methods},
  author={Zhang, Fred and Nanda, Neel},
  booktitle={International Conference on Learning Representations},
  volume={2024},
  pages={1651--1678},
  year={2024}
}

@article{lindsey2025biology,
  author={Lindsey, Jack and Gurnee, Wes and Ameisen, Emmanuel and Chen, Brian and Pearce, Adam and Turner, Nicholas L. and Citro, Craig and Abrahams, David and Carter, Shan and Hosmer, Basil and Marcus, Jonathan and Sklar, Michael and Templeton, Adly and Bricken, Trenton and McDougall, Callum and Cunningham, Hoagy and Henighan, Thomas and Jermyn, Adam and Jones, Andy and Persic, Andrew and Qi, Zhenyi and Thompson, T. Ben and Zimmerman, Sam and Rivoire, Kelley and Conerly, Thomas and Olah, Chris and Batson, Joshua},
  title={On the Biology of a Large Language Model},
  journal={Transformer Circuits Thread},
  year={2025},
  url={https://transformer-circuits.pub/2025/attribution-graphs/biology.html}
}

@article{olmo2025olmo,
  title={Olmo 3},
  author={Olmo, Team and Ettinger, Allyson and Bertsch, Amanda and Kuehl, Bailey and Graham, David and Heineman, David and Groeneveld, Dirk and Brahman, Faeze and Timbers, Finbarr and Ivison, Hamish and others},
  journal={arXiv preprint arXiv:2512.13961},
  year={2025}
}

@article{team2026gemma,
  title={Gemma 4 technical report},
  author={Team, Gemma and Abd, Sherif El and Aggarwal, Vaibhav and Algayres, Robin and Andreev, Alek and Bachem, Olivier and Ballantyne, Ian and Brick, Cormac and C{\u{a}}rbune, Victor and Casbon, Michelle and others},
  journal={arXiv preprint arXiv:2607.02770},
  year={2026}
}

@article{team2025qwen3,
  title={Qwen3 technical report},
  author={Team, Qwen and others},
  journal={arXiv preprint arXiv:2505.09388},
  volume={6},
  number={7},
  pages={13},
  year={2025}
}

@article{agarwal2025gpt,
  title={gpt-oss-120b \& gpt-oss-20b model card},
  author={Agarwal, Sandhini and Ahmad, Lama and Ai, Jason and Altman, Sam and Applebaum, Andy and Arbus, Edwin and Arora, Rahul K and Bai, Yu and Baker, Bowen and Bao, Haiming and others},
  journal={arXiv preprint arXiv:2508.10925},
  year={2025}
}

@misc{seed2025seed-oss,
  author={ByteDance Seed Team},
  title={Seed-OSS Open-Source Models},
  year={2025},
  howpublished={\url{https://github.com/ByteDance-Seed/seed-oss}}
}
\bibliographystyle{iclr2027_conference}

\appendix
\section{Appendix}
\subsection{Definitions}
\label{definitions}
\subsubsection{Compositional inference}
\label{appendix/compositionalinference_definition}

We define compositional inferences as inferences that depend on combining two or more relations provided in-context. Let $\mathcal{E}$ denote a set of entities, $r_1,\ldots,r_k$ denote possible relations over elements of $\mathcal{E}$, $q$ denote the relation expressed by a query, $e_0\in\mathcal{E}$ denote the entity to which the query applies, and $C$ denote a composition rule such that $C(r_1,\ldots,r_k)=r_k\circ\cdots\circ r_1=q$. This rule may be supplied by prior knowledge, specified in-context, or inferred from the task itself. Given in-context facts of the form $r_1(e_0)=e_1,\ldots,r_k(e_{k-1})=e_k$, a compositional inference is one that finds an answer entity $e_k$ that satisfies $q(e_0)=e_k$. For example, given $r_{\mathrm{father}}(\mathrm{Jim})=\mathrm{Steve}$, $r_{\mathrm{father}}(\mathrm{Joe})=\mathrm{Jim}$, and $C(r_{\mathrm{father}},r_{\mathrm{father}})=r_{\mathrm{father}}\circ r_{\mathrm{father}}=r_{\mathrm{grandfather}}$, one such compositional inference is the answer to the  query $r_{\mathrm{grandfather}}(\mathrm{Joe})$, which in this case is $\mathrm{Steve}$.
\subsubsection{Causal abstraction}
\label{appendix/causalabstraction}

Our investigation of proactive and retroactive mechanisms relies on the framework of causal abstraction \citep{geiger2021causal, zhang2024towards}. At the heart of this framework lies an \emph{abstract causal model} of each mechanism: a hypothesized set of intermediate variables and causal dependencies that describes how information for a given input sequence $X$ is transformed by an LM into an output token $Y$. The causal model is useful because it allows us to posit the existence of mediating variables $M$ where $X \rightarrow M \rightarrow Y$ \citep{mueller-etal-2026-quest}, and more generally it allows us to represent the LM's underlying computations as a directed graph $G=(V,E)$ whose variables $V={X,M_1,\ldots,M_n,Y}$ represent computational states at specific layers and token positions of the LM, and whose edges specify their causal dependencies \citep{geiger2024causalabstractiontheoreticalfoundation}. Importantly, these variables do not need to correspond to individual neurons or components of the LM, and can instead be used to describe higher-level states that may be instantiated by specific groups of neurons.

We use \emph{interchange interventions} to verify our causal models. Consider a \emph{source} input $x_s$ and a \emph{target} input $x_t$ with different expected LM outputs $Y(x_s)$ and $Y(x_t)$. Interchange interventions involve the construction of inputs $x_s$ and $x_t$ such that a mediator in the causal model takes different values $M(x_s)$ and $M(x_t)$. Because our causal models make explicit claims about how their variables depend on one another, we can derive from them a concrete prediction about how the LM's output $Y_{M \leftarrow M(x_s)}(x_t)$ should change when we replace $M(x_t)$ with $M(x_s)$ while processing $x_t$. Because our causal models also make explicit claims about the absolute token position and the relative layer position of their variables, we can also derive from them a concrete prediction about \emph{where} this intervention on the LM should produce the predicted change in output. We can then test these predictions by patching internal activations from the source run into the target run across token positions and layers; here, an intervention that produces the predicted behavioral change at the predicted location and not at other locations provides evidence for both the existence and location of a hypothesized mediator. In aggregate, these experiments can then provide evidence for a given causal model as a whole.
\subsubsection{Pointers}
\label{appendix/pointer}

The causal models that we refer to in this work build on prior work from the entity binding literature that introduces the concept of a \emph{pointer} \citep{prakash2026language, gur2026mixing}. The pointer mechanism posits that a given in-context entity token at position $i$ is marked with an abstract positional ID $z_i$ which can be passed to a later token when information about the first entity is encountered at the later token. This serves two purposes. First, it allows the LM to represent that two tokens at different positions within an input sequence are referring to the same underlying entity. Second, it supports retrieval: $z_i$ can be transformed into a key $k(z_i)$ at the original token position and a query $q(z_i)$ at a later token position that allows attention heads at the later position to attend back to the original position and copy information stored there through its value projection. In this way, the mechanism allows the LM to pass forward a lightweight reference, ie. a `pointer', to an earlier entity and retrieve information associated with that entity when needed. 

In our causal models of the proactive and retroactive mechanisms, we use the pointer mechanism as a primitive for transmitting intermediate relational information between token positions. We extend the pointer mechanism such that positional IDs $z_i$ can be transformed into keys and queries that mark relations of IDs $r_k(z_i)$ in addition to just the IDs themselves. 

\subsection{Extended methods}
\label{extendedmethods}
\subsubsection{Entity names}
\label{appendix/extendedmethods/entitynames}

Here we list the token lists that we sample from to instantiate prompts from our prompt templates (i.e. prompt template~\ref{prompt_template}, and the additional templates shown in Figure~\ref{othertasks}). In total we use lists of 16 tokens for building types, 44 tokens for female names, 135 tokens for male names, 10 tokens for tools, and 13 tokens for vehicle types. Lists of candidate words were initially generated with the assistance of ChatGPT before they were filtered down to single token words according to Llama 3.1's tokenizer. 

\begin{wordlistbox}{female names}
\small\ttfamily
Mary, Elizabeth, Jennifer, Susan, Sarah, Jessica, Karen, Lisa, Anna,
Emily, Carol, Michelle, Laura, Emma, Amy, Virginia, Alice, Rachel,
Maria, Grace, Victoria, Rose, Ann, Charlotte, Jane, Ruby, Crystal,
Anne, April, Chelsea, Beth, Georgia, Ana, Ada, Hope, Kate, Summer,
May, Hillary, Una, Meg, Liv, Arial, Vy
\end{wordlistbox}

\begin{wordlistbox}{male names}
\small\ttfamily
James, Michael, Robert, John, David, Christopher, Richard, Mark, Jason,
Thomas, Charles, Gary, Daniel, Brian, Andrew, Jacob, Justin, Larry,
Joseph, Scott, Kevin, Brandon, George, Paul, Anthony, Adam, Eric,
Stephen, Jeremy, Edward, Alexander, Jerry, Frank, Christian, Todd,
Aaron, Patrick, Bruce, Roger, Jose, Jack, Jackson, Keith, Mike, Sean,
Peter, Henry, Steve, Craig, Arthur, Luke, Albert, Connor, Harry, Jeff,
Alan, Carl, Tony, Juan, Joe, Howard, Roy, Leo, Johnny, Louis, Tim,
Carlos, Ian, Fred, Jesus, Philip, Martin, Cole, Marcus, Jim, Rick,
Greg, Jay, Allen, Tom, Dean, Jon, Roman, Bill, Jake, Don, Grant, Gene,
Mario, Bob, Lewis, King, Leon, Brad, Kent, Andre, Ty, Guy, Clinton,
Theo, Marco, Neil, Ace, Ron, Ross, Doug, Ken, Ted, Simon, Hugh,
Junior, Wilson, Chuck, Ben, Neal, Prince, Dick, Nick, Pat, Matt, Will,
Ed, Phil, Ford, Case, Hal, Tre, Trace, Josh, Rod, Al, Stan, Mitch,
Mac, Russ
\end{wordlistbox}


\begin{wordlistbox}{tools}
\small\ttfamily
hammer, axe, knife, hoe, file, level, brush, clamp, pick, torch
\end{wordlistbox}

\begin{wordlistbox}{vehicles}
\small\ttfamily
car, truck, van, bus, train, boat, ship, jet, bike, cab, tractor, tram,
rocket
\end{wordlistbox}

\begin{wordlistbox}{buildings}
\small\ttfamily
warehouse, shed, house, store, shop, factory, station, tower, castle,
school, church, hospital, hotel, office, library, arena
\end{wordlistbox}
\subsubsection{`Double-source patching' to disentangle intermediate variables}
\label{appendix/doublepatching}

\begin{figure}[t]
\begin{center}
   \includegraphics[width=\linewidth]{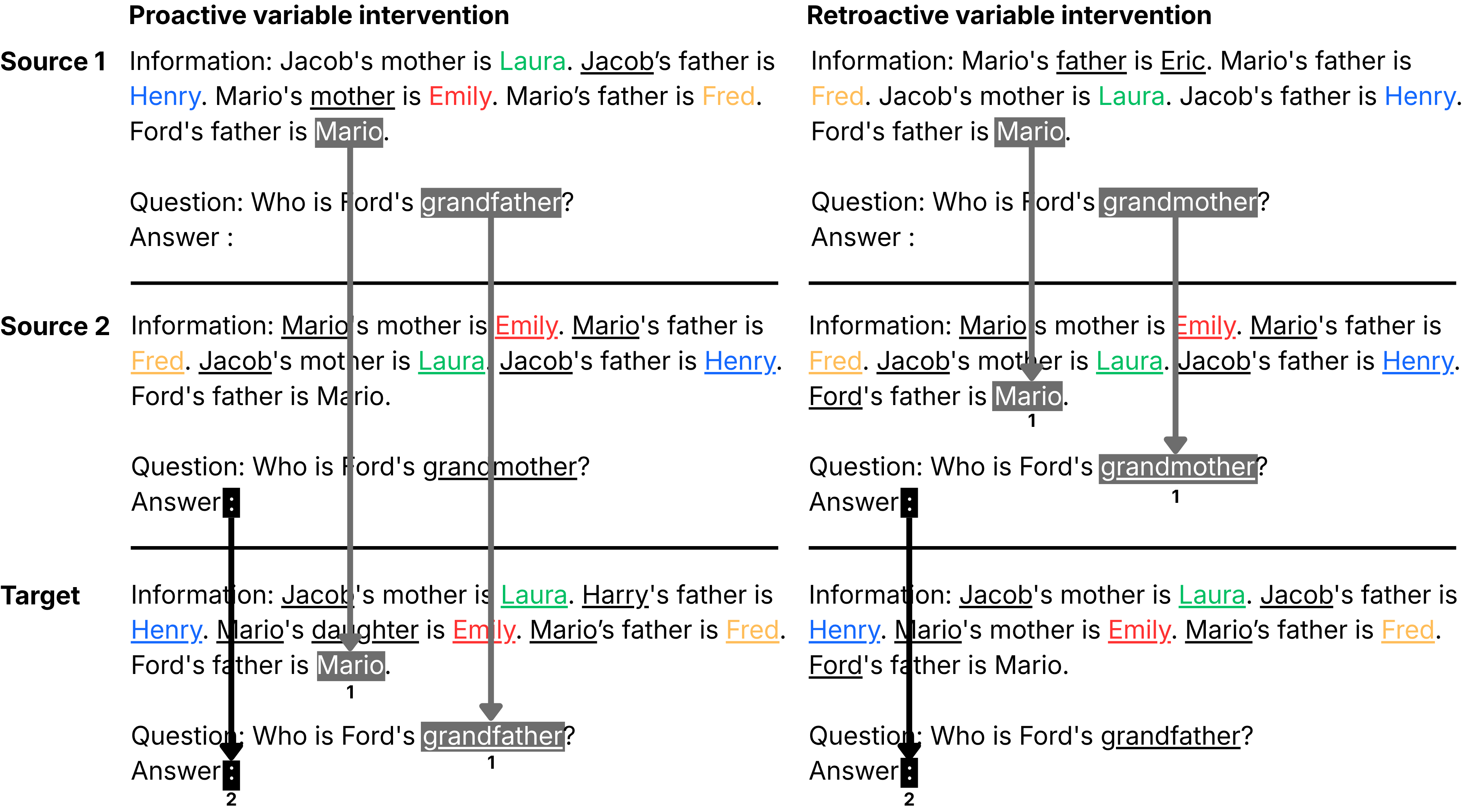}
\end{center}
   \caption{{\bf Double-source activation patching prompt examples.} Gray patches are executed at all layers, while black patches are executed layer by layer.}
   \label{fig:appendix_doublepatch}
\end{figure}

In Figure~\ref{fig:fig4}C we include results for two patching experiments that rely on a `double source' patching design that we did not describe in main text: the `proactive-only variables' experiment, and the `retroactive-only variables' experiment. These experiments were motivated by our realization that patching from source to target in the naive mixed variables setting (depicted in Figure~\ref{fig:fig4}A) was muddying our results because it involved patching both proactive and retroactive representations which sometimes pulled in different directions. Although the final result in the left panel of Figure~\ref{fig:fig4}C did resemble a mix of both mechanisms, we were unsatisfied with this sole result and wanted to design experiments that could intervene on only the proactive variables, or only the retroactive variables.

These experiments are depicted in Figure~\ref{fig:appendix_doublepatch}. The broad idea here is that we can patch from two source prompts, either sequentially or in parallel, in order to negate the effect of swapping representations for one mechanism while maintaining the effect of swapping representations of the other, under the experimental design of Figure~\ref{fig:fig4}A. In the proactive-only variable intervention (left column of Figure~\ref{fig:appendix_doublepatch}), we use a parallel approach where we patch from the first source prompt into the target prompt at all layers while patching from the second source prompt into the target prompt incrementally. Here, the two source prompts and the target prompt is designed to prevent the model from producing outputs via the retroactive mechanism, while enabling it to use the proactive mechanism. In the retroactive-only variable intervention (right column of Figure~\ref{fig:appendix_doublepatch}), we use a sequential approach where we first patch from the first source prompt into the second source prompt at all layers, and then we patch from the modified second source prompt into the target prompt. Here, the prompts are designed to prevent the model from using the proactive mechanism, while enabling it to use the retroactive mechanism.

\subsection{Extended results}
\label{extendedresults}
\begin{figure}[p]
\begin{center}
   \includegraphics[width=\linewidth]{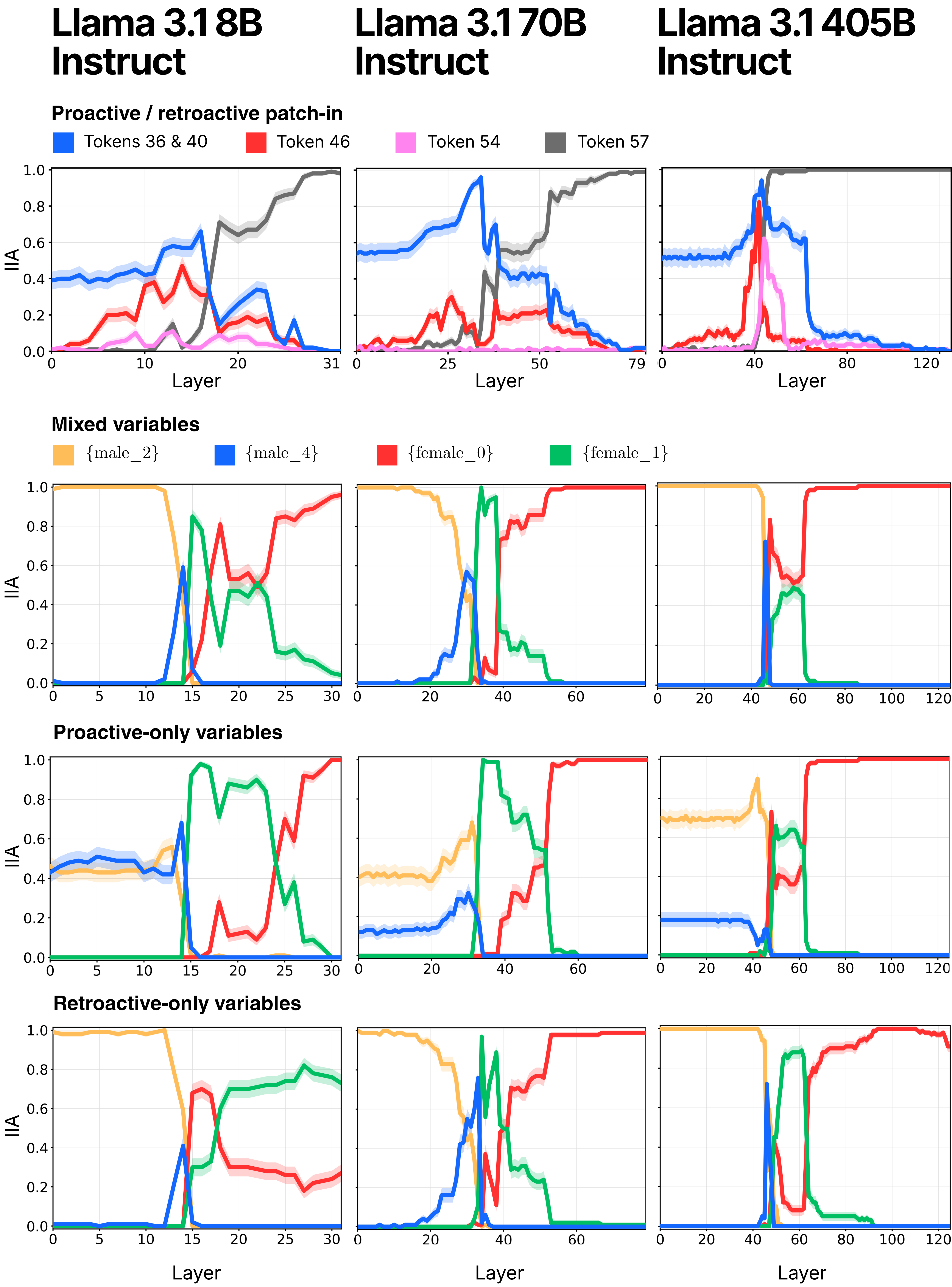}
\end{center}
   \caption{{\bf Experimental results for other Llama 3.1 Instruct models on the grandfather task.} We run the same experiments as in Sections~\ref{proactive_existence}, \ref{retroactive_existence}, and \ref{intermediate variables} on Llama 3.1 8B Instruct (column 1) and Llama 3.1 70B Instruct (column 2). The same results for Llama 3.1 405B Instruct that we displayed in the main text are also included here in column 3 for ease of comparison. 70B Instruct clearly uses the retroactive mechanism to solve the grandfather task while 8B Instruct does not appear to fit either mechanism's predictions well.}
   \label{fig:appendix_othermodels}
\end{figure}

\begin{figure}[t]
\begin{center}
   \includegraphics[width=\linewidth]{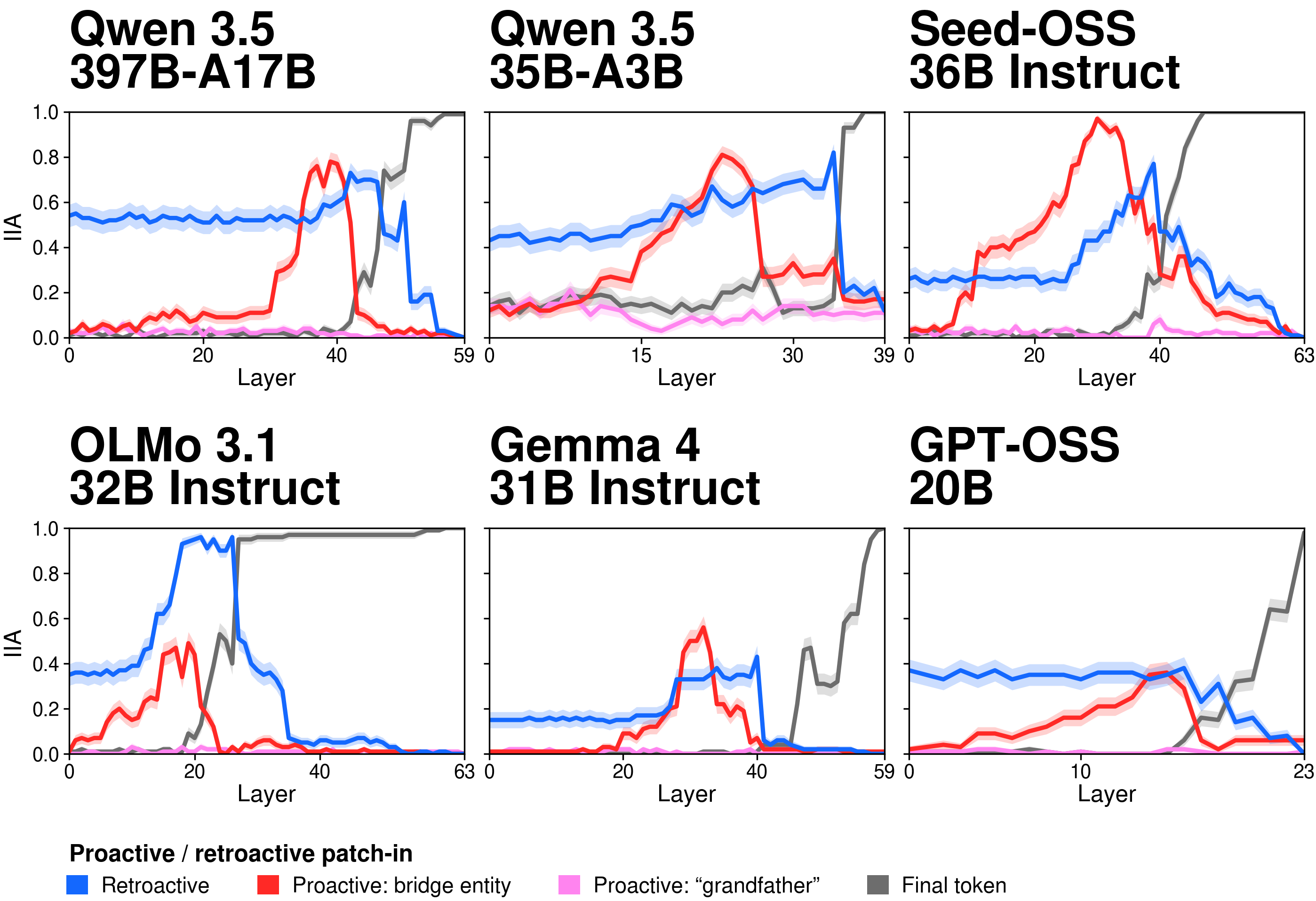}
\end{center}
   \caption{\rev{{\bf Experimental results for other LMs on the grandfather task.} We run the same experiments as in Sections~\ref{proactive_existence} and \ref{retroactive_existence} on Qwen 3.5 397B A17B, Qwen 3.5 35B A3B, Seed-OSS 36B Instruct, Olmo 3.1 32B Instruct, Gemma 4 31B Instruct, and GPT-OSS 20B. Each LM exhibits at least some adherence with the predictions of the proactive and retroactive mechanisms. For models such as Qwen 3.5 397B and 35B, the effect is particularly strong. Interestingly, the secondary proactive patch-in effect at the `grandfather' token position does not appear to hold in any model other than Llama 3.1 405B Instruct.}}
   \label{fig:appendix_othermodels2}
\end{figure}

\subsubsection{Other Llama 3.1 models}
\label{othermodels}

We ran the experiments detailed in Sections~\ref{proactive_existence}, \ref{retroactive_existence}, and \ref{intermediate variables} across the Llama 3.1 Instruct family of models and display their results in Figure~\ref{fig:appendix_othermodels}. Results for 405B Instruct, which are identical to what is shown and discussed in main text, are included for ease of comparison. Our results demonstrate that both Llama 3.1 8B Instruct and Llama 3.1 70B Instruct do not have a clear tendency to use the type of proactive representation that we detail in Section~\ref{mechanism_breakdown}. Although 8B Instruct achieves an IIA of just under 0.5 when we perform the proactive patch-in experiment at token 46 (red line, top left panel of Figure~\ref{fig:appendix_othermodels}) and an IIA of just under 0.7 when we perform the retroactive patch-in experiments at tokens 36 and 40 (with all other tokens frozen, blue line of top left panel), its proactive-only and retroactive-only patches produce results that diverge from the predictions of our causal models of either mechanism. 70B Instruct, on the other hand, produces results that are clearly consistent with a retroactive-only approach to solving the grandfather inference: there is little effect for the proactive-patchin experiment (red and pink lines, top-middle panel), while the mixed and retroactive-only variables experiments are perfectly aligned with the predictions of the retroactive mechanism, and the proactive-only variables experiment is neatly aligned with the predictions of a missing proactive mechanism.

These results correspond with differences in task accuracy: across 1000 instantiations of prompt template~\ref{prompt_template}, 8B Instruct predicts \texttt{\{male\_2\}} as its next token prediction 81.9\% of the time while 70B Instruct predicts \texttt{\{male\_2\}} 92.9\% of the time and 405B Instruct predicts \texttt{\{male\_2\}} 100\% of the time. They therefore support (but do not confirm) the hypothesis that the proactive and retroactive mechanisms are necessary for making robust compositional inferences. Our broader hypothesis is that 8B Instruct utilizes a mixture of heuristics to make the inference, ie. it does not necessarily rely on a reasoning process that is as amenable to the clean and symbolic characterization of the proactive and retroactive mechanisms, and that the proactive and retroactive mechanisms may emerge with scale, with the retroactive mechanism emerging first and the proactive mechanism emerging later.

\rev{\subsubsection{Other model families}
\label{othermodels2}
We also ran the experiments detailed in Sections~\ref{proactive_existence} and \ref{retroactive_existence} on several other language models and display their results in Figure~\ref{fig:appendix_othermodels2}. These results provide evidence for the existence of the proactive and retroactive mechanisms across a broad range of language models, including in models post-trained to produce reasoning traces (an ability that we did not utilize to generate these results). Notably, we could not reproduce the secondary proactive patch-in effect at the `grandfather' position in any model other than Llama 3.1 405B Instruct. Although the relative layers at which the proactive and retroactive patch-in effects are greatest varies between models, it appears to be true across the board that the proactive patch-in effect peaks before the retroactive patch-in effect. From these results, it seems clear that the proactive and retroactive mechanisms do exist across a broad range of model families, even if the extent to which either mechanism is utilized may vary from model to model.}

\subsubsection{Other tasks}
\label{othertasks}

\begin{figure}[t]
\begin{center}
   \includegraphics[width=\linewidth]{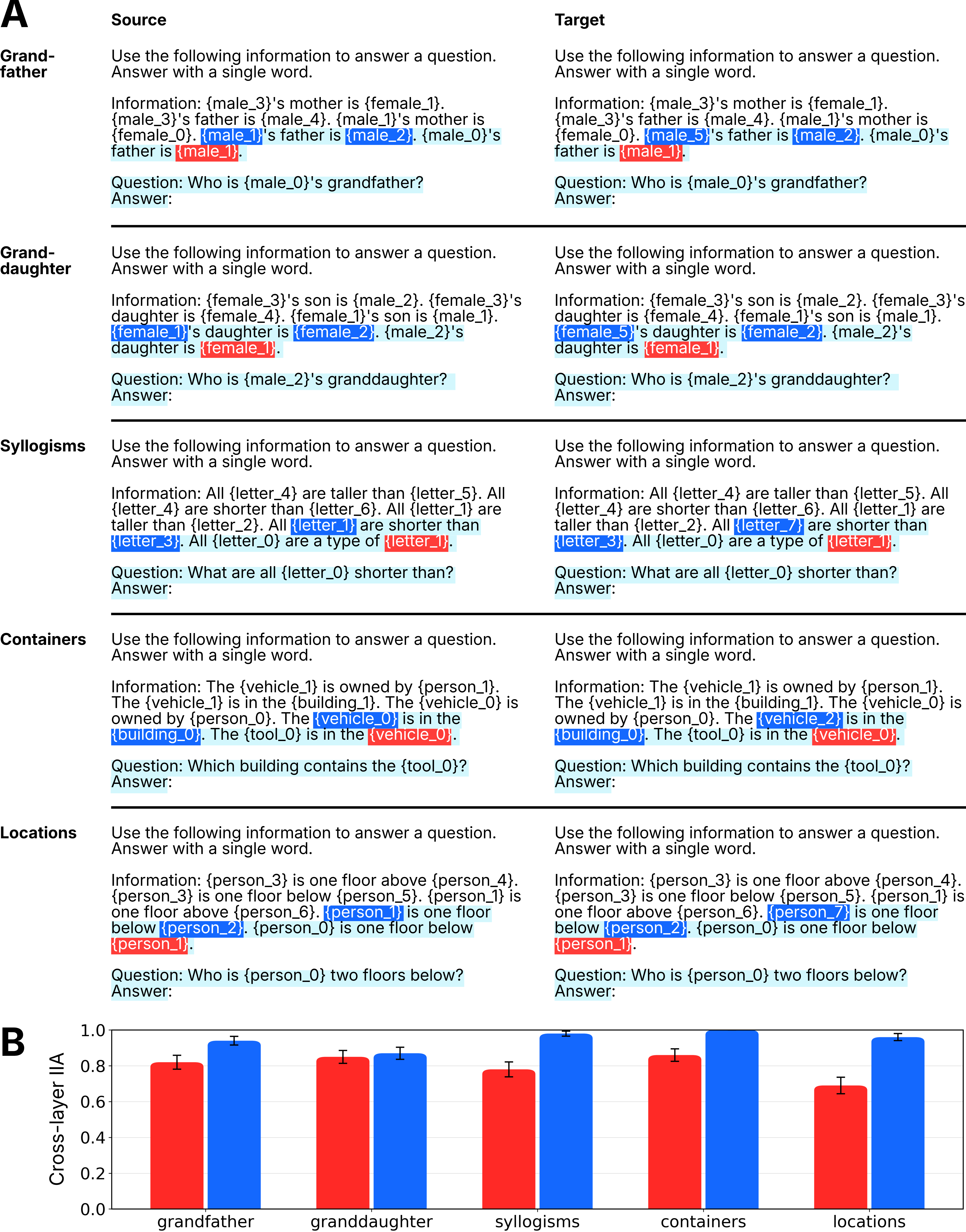}
\end{center}
   \caption{{\bf Other tasks.} \textbf{A)} Prompt templates for four other compositional inference task settings, alongside our original grandfather inference task in the top row. \textbf{B)} Cross-layer IIA for our proactive (red) and retroactive (blue) patch-in experiments for each prompt template.}
   \label{fig:appendix_othertasks}
\end{figure}

We also ran the experiments detailed in Sections~\ref{proactive_existence} and \ref{retroactive_existence} on a number of other tasks using 405B Instruct. These tasks include a granddaughter inference task, a syllogisms task, a containment task, and a locations task, detailed in Figure~\ref{fig:appendix_othertasks}A.
405B Instruct achieves 100\% accuracy for each of these tasks. As Figure~\ref{fig:appendix_othertasks}B demonstrates, our proactive and retroactive patch-in experiments tend to work just as well on these tasks as they do on the grandfather inference task that we focus on in main text. Our results therefore indicate that the proactive and retroactive mechanisms apply to each of these additional tasks.

One caveat to our task selection is that all of our tasks share the same higher level structure, where: 1. the final two premises are the ones required for the compositional inference, 2. the final premise corresponds to the first premise in the inference (ie. `B $\rightarrow$ C. A $\rightarrow$ B'), and 3. the target prompt modifies the source prompt by changing the first entity in the second last premise. In exploratory work, we found that these details do sometimes matter with respect to the utility of the proactive and retroactive mechanisms. For example, separating the two premises required for the compositional inference by presenting a number of irrelevant premises in between them can lead to decreased utility of the proactive mechanism. We suspect that this relates to our point in Section~\ref{whytwo}; it seems plausible that by separating the two premises, we also reduce the LM's expectation that it will be asked a question that requires it to connect them. Another example is that our task setup is sensitive to which token is perturbed between the source and target prompts. If we modify the first entity of the final premise rather than the first entity of the second last premise, we find that 405B Instruct under the patched target overwhelmingly prefers to predict ` Not' rather than any of the entity tokens. This preference is strong enough to wash away the effects of the proactive and retroactive patch-ins. Here we hypothesize that there are other mechanisms at play, such as a mechanism that independently determines whether the question is answerable given the premise statements regardless of what retroactive and proactive representations are available to the LM, and that this mechanism for some reason activates more strongly in one condition than the other. 

Broadly, then, we conclude that the mechanisms we discuss in this work do indeed generalize across different task settings. However, understanding how these mechanisms interact with other mechanisms and expanding our understanding of the resource-rational perspective on proactive computation remain as interesting topics of future investigation that we are excited to pursue.

\subsubsection{The proactive representation at token position 54}
\label{appendix/proactive54}

For Llama 3.1 405B Instruct, we were initially surprised to find an effect at token position 54, i.e. the `grandfather' token in the question, which is not specifically predicted by our causal model of the proactive mechanism in Figure~\ref{fig:fig1}. Is the proactive representation at position 54 independently formed, or is it copied from position 46 (the third `\texttt{male\_\{1\}}' token)? To answer this question we ran one additional experiment where we masked 405B-I's ability to attend from token position 54 to token position 36 (the token that differs between source and target) while processing the source prompt, and another where we masked its ability to attend from token position 54 to token position 46 while processing the source prompt. We found that performing the same activation patching experiment did not affect the former, but collapsed the effect for the latter. This suggests that the proactive representation at position 54 is a later copy of the representation at 46, rather than an independently formed representation.
\subsubsection{The `Attribute enrichment' hypothesis}
\label{appendix/extendedresults/attributeenrichment}

One alternate hypothesis that could also explain our proactive patch-in results from Section~\ref{proactive_existence} is that 405B-I aggregates relations at the third `\texttt{\{male\_1\}}' position but does not actually compose the information proactively (i.e. in Figure~\ref{fig:fig1}, it may store `Jim's father is Tom' and `Tom's father is Steve' over `Tom', but not `Jim's grandfather is Tom'). We will refer to this hypothesis as the `attribute enrichment' hypothesis. Although Figure~\ref{fig:fig3} demonstrates that the third `\texttt{\{male\_1\}}' token position mediates the answer to the query `Who is \texttt{\{male\_0\}}'s grandfather', it could also be true that it does so by storing both `\texttt{\{male\_1\}}'s father is \texttt{\{male\_2\}}' and `\texttt{\{male\_0\}}'s father is \texttt{\{male\_1\}}'. Under the attribute enrichment hypothesis, our proactive mechanism would just be a different instance of the retroactive mechanism, where the mediating variables compress from two token positions into one.

The strongest piece of evidence that we have against this hypothesis is that the proactive patch-in experiment leads to only a 5\% cross-layer IIA for `\texttt{\{male\_2\}}' if we change the question to be `Who is \texttt{\{male\_1\}}'s father' rather than `Who is \texttt{\{male\_0\}}'s grandfather'. In other words, patching at the third `\texttt{\{male\_1\}}' position, i.e. the same position that we claim carries a proactive representation, does not lead to an effect that is predicted by attribute enrichment. In addition, Figure~\ref{fig:fig4} also illustrates what is stored within the final `:' token: here, the early red peak in IIA that is visible in both the mixed and proactive-only columns of Figure~\ref{fig:fig4}C suggests that our patching experiments are replacing the query `Who is \texttt{\{male\_0\}}'s grandfather' with `Who is \texttt{\{male\_0\}}'s grandmother'. This is the only explanation that we have for the early red peak, which is not otherwise predicted by either the attribute enrichment hypothesis or the retroactive mechanism. The attribute enrichment hypothesis also does not explain or predict our great-grandfather intervention experiment from Section~\ref{deeper} -- under this hypothesis, there is no clear reason why the proactive patch-in experiment should produce an effect when the retroactive patch-in experiment does not. We therefore treat the attribute enrichment hypothesis as an interesting hypothesis for a potential third mechanism that operates in parallel to our proactive and retroactive mechanisms, but not as one that displaces the validity of the proactive mechanism.

\end{document}